\pdfoutput=1
\documentclass[11pt]{article}
\usepackage[margin=1in]{geometry}
\usepackage[T1]{fontenc}
\usepackage{lmodern}
\usepackage{amsmath,amssymb,amsthm,mathtools}
\usepackage{graphicx}
\usepackage{booktabs}
\usepackage{enumitem}
\usepackage{xcolor}
\usepackage[colorlinks,linkcolor=blue!50!black,citecolor=green!40!black,urlcolor=blue!50!black]{hyperref}
\usepackage[capitalise,nameinlink]{cleveref}

\newtheorem{theorem}{Theorem}
\newtheorem{lemma}[theorem]{Lemma}
\newtheorem{proposition}[theorem]{Proposition}
\newtheorem{corollary}[theorem]{Corollary}
\theoremstyle{definition}
\newtheorem{definition}[theorem]{Definition}
\theoremstyle{remark}
\newtheorem{remark}[theorem]{Remark}

\newcommand{\E}{\mathbb{E}}
\renewcommand{\Pr}{\mathbb{P}}
\newcommand{\1}{\mathbf{1}}
\newcommand{\V}{\mathcal{V}}
\newcommand{\F}{\mathcal{F}}
\newcommand{\KL}{\mathrm{KL}}
\newcommand{\ctx}{\mathrm{ctx}}
\newcommand{\Bin}{\mathrm{Bin}}
\newcommand{\eps}{\varepsilon}
\newcommand{\Fr}{\mathsf{F}}
\DeclareMathOperator*{\argmax}{arg\,max}

\title{Superposition and Dilution of Language-Model Watermarks\\ under Multi-Teacher Distillation}
\author{Jiayu Li\\[2pt] \texttt{lijiayu2027@outlook.com}}
\date{November 2026}

\begin{document}
\maketitle

\begin{abstract}
Providers watermark the outputs of large language models partly so that a model
distilled from those outputs inherits a detectable trace. We ask what happens when a
student is distilled from \emph{several} watermarked teachers, each holding an
independent secret key: do the watermarks superpose, and can each still be detected?
We give a model in which the question has a sharp answer.
Independent keys never interfere: in the student, teacher $i$'s signal is its
single-teacher signal scaled by the weight $\alpha_i$ the student gives to teacher~$i$.
All $K$ watermarks therefore remain detectable, and the only cost is dilution, whose
size depends on the watermark and on the student.
(i)~For red--green watermarks with bias $\delta$ and a common base model, a token-mixing
student needs $\Theta\bigl(\log(1/\eta)/(\alpha_i^2\delta^2)\bigr)$ tokens at false-positive
rate $\eta$ and constant power; with $K$ equal teachers the cost is quadratic in $K$.
(ii)~For every watermark and every student in our class,
$\Omega\bigl(\log(1/\eta)/(\alpha_i H)\bigr)$ tokens are necessary, where $H$ is the per-token
entropy; under token mixing, $\Omega(\log(1/\beta)/\alpha_i)$ are also necessary for miss
rate $\beta$.
(iii)~When the per-token min-entropy is large, a distortion-free watermark (the Gumbel
scheme) with a tail-count detector attains these bounds up to constants, so it dilutes
linearly, not quadratically.
(iv)~A perfect student, which reproduces the mixture of the teachers' document
distributions, does not superpose the watermarks but \emph{segregates} them: each
document carries one full-strength watermark, no detector finds teacher $i$ in a single
document with probability much above $\alpha_i$, and the total cost is linear in
$1/\alpha_i$ up to a logarithm.
Thus $n$ student tokens can identify $\Theta(\sqrt{n})$ equally weighted red--green
teachers under token mixing, up to logarithms, against nearly $n$ for Gumbel teachers.
\end{abstract}

\section{Introduction}

A text watermark biases a language model's sampling with a secret key so that the
key holder can later test whether a piece of text came from the model
\cite{kirchenbauer2023watermark,aaronson2022lecture}. One motivation is
provenance of \emph{models} as well as of text: if a competitor trains a student on a
watermarked teacher's outputs, the student learns the bias, and its own outputs test
positive. This effect is called radioactivity, and it has been observed empirically
\cite{sander2024radioactive,gu2024learnability}.

A student is rarely trained on one source. A realistic distillation pipeline mixes the
outputs of several commercial models, each watermarked under its own key, with
unwatermarked data. This raises the question of this paper:

\begin{quote}
\emph{If a student is distilled from $K$ watermarked teachers, do the $K$ watermarks
superpose in the student? Can each teacher detect its own? How many student tokens does
that take, and what is the best any detector could do?}
\end{quote}

\paragraph{Summary of results.}
We work in the random-oracle model for keys and study \emph{selector students}: at each
position the student emits a token from one of the teachers' next-token laws, the choice
being made by a process that does not see the keys (\cref{sec:model}). The class contains
the two natural idealisations of distillation, the \emph{token-mixing} student, whose
next-token law is the $\alpha$-weighted average of the teachers' laws, and the
\emph{segregating} student, which reproduces the mixture of the teachers' document
distributions and is the limit of perfect maximum-likelihood training. Throughout,
$\alpha_i$ is the weight of teacher~$i$, $\eta$ the false-positive rate and $\beta$ the
miss rate.

\begin{center}
\small
\begin{tabular}{@{}lll@{}}
\toprule
Setting & Tokens to detect teacher $i$ & Where \\
\midrule
Red--green, token mixing & $\Theta\!\bigl(\log(1/\eta)\,/\,(\alpha_i^2\delta^2)\bigr)$ &
  \cref{thm:soft-ub,thm:soft-lb} \\
Any watermark, any selector student & $\Omega\!\bigl(\log(1/\eta)\,/\,(\alpha_i H)\bigr)$ & \cref{thm:universal}(i) \\
Any watermark, token mixing & $\Omega\!\bigl(\log(1/\beta)\,/\,\alpha_i\bigr)$ & \cref{thm:universal}(ii) \\
Gumbel, token mixing, high min-entropy & $O\!\bigl(\log(1/\eta)\,/\,(\alpha_i H_\infty) + \log(1/\beta)\,/\,\alpha_i\bigr)$ &
  \cref{thm:sharp} \\
Red--green, segregating student & $O\!\bigl(\log(1/\beta)\log(1/(\alpha_i\eta\beta))\,/\,(\alpha_i\eps^2)\bigr)$ &
  \cref{thm:segregation} \\
\bottomrule
\end{tabular}
\end{center}

\noindent Each row holds under the hypotheses of the theorem it cites; in particular the
first row assumes a common base model, constant power and a constant fraction of fresh
positions, and the fourth assumes $H_\infty\ge2\log(1/\alpha_i)+8$. Here $\eps$ is the
per-token strength of the watermark, $H$ the per-token entropy and $H_\infty$ the per-token
min-entropy. The answer to the question is therefore: \emph{yes, the watermarks coexist and
each stays detectable; they do not interfere with one another, but each is diluted by its
weight.} Three points are worth stating separately.

\begin{enumerate}[leftmargin=*,itemsep=2pt]
\item \textbf{No interference.} For a detector that scores each token against its own
key, text produced under any other independent key behaves exactly like unwatermarked
text (\cref{lem:superposition}). The other teachers contribute no bias and no excess
variance; only $\alpha_i$ matters, not $K$ or how the remaining weight is split.
\item \textbf{Soft versus sharp.} Dilution turns detection into a sparse-mixture testing
problem. A watermark that shifts every token slightly loses a factor $\alpha_i^2$ of
signal-to-noise; a watermark that makes rare, near-deterministic events loses only
$\alpha_i$, provided each token has enough entropy. The gap between the two is the gap between $K^2$ and $K$.
\item \textbf{Superposition versus segregation.} A better student is not harder to trace.
A student that models the teachers well enough to keep each document consistent with a
single teacher concentrates each watermark in a fraction $\alpha_i$ of its documents,
which is easier to detect in total than uniform dilution of a soft watermark.
\end{enumerate}

\paragraph{Limits of the model.} Our students are idealised: they reproduce teacher
next-token laws exactly on the contexts where they imitate a teacher. Real students learn
a watermark imperfectly. \Cref{sec:consequences} treats two such effects, unwatermarked
training data and the fact that a student can only have learned a key on contexts that
occurred in its training set; a full theory of imperfect learning is left open
(\cref{sec:open}).

\section{Model}\label{sec:model}

Let $\V$ be a finite vocabulary. A language model $p$ assigns to each prefix
$x_{<t}\in\V^{*}$ a next-token law $p(\cdot\mid x_{<t})$ on $\V$. Logarithms are natural.

\paragraph{Keys and watermarks.} Fix a context map $\ctx:\V^{*}\to\mathcal{C}$, for example
the last $h$ tokens of the prefix. A \emph{key} is a random oracle
$k=(\omega_k(c))_{c\in\mathcal{C}}$ whose entries are i.i.d.\ draws from a seed space
$\Omega$. A \emph{watermarking scheme} is a map $\Gamma$ that takes a law $p$ on $\V$ and a
seed $\omega$ and returns a law $\Gamma(p,\omega)$ on $\V$. A teacher with model $p$ and key
$k$ generates $x_t\sim\Gamma\bigl(p(\cdot\mid x_{<t}),\,\omega_k(\ctx(x_{<t}))\bigr)$. We use two
schemes.

\begin{itemize}[leftmargin=*,itemsep=2pt]
\item \emph{Red--green} with parameters $\gamma\in(0,1)$, $\delta>0$: the seed is a set
$G\subseteq\V$ containing each token independently with probability $\gamma$, and
$\Gamma(p,G)(v)\propto p(v)\,e^{\delta\1[v\in G]}$. This is a \emph{soft} scheme: the likelihood
ratio $\Gamma(p,G)(v)/p(v)$ lies in $[e^{-\delta},e^{\delta}]$.
\item \emph{Gumbel}: the seed is $r\in[0,1]^{\V}$ with i.i.d.\ uniform entries, and
$\Gamma(p,r)$ is the point mass on $\argmax_{v:\,p(v)>0} r_v^{1/p(v)}$. This is a \emph{sharp}
scheme: given the seed the token is deterministic, yet averaged over the seed its law is
exactly $p$.
\end{itemize}

\paragraph{Teachers.} There are teachers $j=1,\dots,K$ with models $p^{(j)}$ and
independent keys $k_j$, and optionally a source $j=0$ that is unwatermarked. We write
$p_j(\cdot\mid x_{<t})$ for teacher $j$'s watermarked next-token law, which depends on $k_j$.

\begin{definition}[Selector student]\label{def:selector}
A selector student is specified by kernels $\pi_t(\cdot\mid J_{<t},x_{<t})$ on
$\{0,\dots,K\}$ that do not depend on the keys. It generates $x_1,\dots,x_n$ by drawing
$J_t\sim\pi_t(\cdot\mid J_{<t},x_{<t})$ and then $x_t\sim p_{J_t}(\cdot\mid x_{<t})$, using
private randomness that is independent of the keys.
The \emph{weight} of teacher $i$ is $\alpha_i=\frac1n\sum_{t}\Pr(J_t=i)$ and its
\emph{occupation time} is $T_i=\#\{t:J_t=i\}$.
\end{definition}

Two members of the class matter most.
The \emph{token-mixing} student draws the $J_t$ i.i.d.\ from $\alpha$; its next-token law is
$\sum_j\alpha_j p_j(\cdot\mid x_{<t})$. It is what a student converges to when it imitates the
teachers' conditional laws but cannot tell from the prefix which teacher it is imitating.
The \emph{segregating} student draws $J_1\sim\alpha$ and sets $J_t=J_1$ for all $t$; its
output law is the mixture $\sum_j\alpha_jP_j$ of the teachers' document laws $P_j$, which is
exactly the population minimiser of the log-loss on a corpus containing a fraction $\alpha_j$
of documents from teacher $j$. Between them lie \emph{switching} students, which keep $J_t=J_{t-1}$
with probability $1-\sigma$ and redraw from $\alpha$ otherwise.

\begin{remark}[The segregating student as a Bayes mixture]\label{rem:bayes}
By Bayes' rule the segregating student's next-token law is
$\sum_j w_{j}(x_{<t})\,p_j(\cdot\mid x_{<t})$ with posterior weights $w_j(x_{<t})\propto
\alpha_jP_j(x_{<t})$. The process $w_i(x_{<t})$ is a martingale with mean $\alpha_i$, and it
approaches $\1[J_1=i]$ as the document grows whenever the teachers' document laws can be
told apart from long samples. Token mixing and segregation thus give teacher $i$ the same
\emph{average} weight at every position and differ only in how that weight is distributed
across documents.
\end{remark}

\paragraph{Detectors.} A detector for teacher $i$ is a map $D(x,k_i,z)\in\{0,1\}$, where $z$
is side information such as the other keys and all the models. It is \emph{$\eta$-valid} if
$\Pr(D=1)\le\eta$ whenever $(x,z)$ is independent of $k_i$, and it has \emph{power} $1-\beta$
against a student if $\Pr(D=1)\ge1-\beta$ when $x$ is the student's output and
$z=(k_j)_{j\ne i}$. Lower bounds are proved against detectors with this side information and
so hold a fortiori for detectors without it. Our upper bounds use only $x$ and $k_i$.

\paragraph{Fresh positions.} Position $t$ is \emph{fresh} if $\ctx(x_{<t})\ne\ctx(x_{<s})$ for
all $s<t$. Let $\Fr$ be the set of fresh positions and $N=|\Fr|$; both are functions of $x$
alone. Scoring only fresh positions is the usual de-duplication step of practical detectors.

\section{Independent keys do not interfere}

A \emph{score} is a bounded function $s:\Omega\times\V\to\mathbb{R}$. It is \emph{null-calibrated}
with mean $\mu_0$ if $\E_{\omega}[s(\omega,v)]=\mu_0$ for every fixed $v\in\V$. The red--green
score $s(G,v)=\1[v\in G]$ is null-calibrated with $\mu_0=\gamma$, and for Gumbel so is
$s(r,v)=\1[r_v\ge1-\tau]$ with $\mu_0=\tau$. The \emph{strength} of scheme $\Gamma$ on a law
$p$ under score $s$ is
\[
\eps_s(p)\;=\;\E_{\omega}\,\E_{v\sim\Gamma(p,\omega)}\bigl[s(\omega,v)\bigr]-\mu_0 .
\]

\begin{lemma}[Superposition identity]\label{lem:superposition}
Let $x$ be generated by a selector student, let $s$ be null-calibrated, and write
$c_t=\ctx(x_{<t})$ and $Y_t=s(\omega_{k_i}(c_t),x_t)$. Let $\F_{t-1}$ be generated by
$x_{<t}$, $J_{\le t}$ and all seeds $\omega_{k_j}(c_s)$, $s<t$. On the event that $t$ is fresh,
\[
\E\bigl[Y_t\mid\F_{t-1}\bigr]\;=\;\mu_0+\1[J_t=i]\;\eps_s\bigl(p^{(i)}(\cdot\mid x_{<t})\bigr).
\]
Consequently, again on the event that $t$ is fresh, the conditional mean of $Y_t$ given
$x_{<t}$, $J_{<t}$ and the seeds at earlier contexts is
$\mu_0+\pi_t(i\mid J_{<t},x_{<t})\,\eps_s(p^{(i)}(\cdot\mid x_{<t}))$.
\end{lemma}

\begin{proof}
Sample the oracles lazily: $\omega_{k_j}(c)$ is drawn the first time context $c$ is reached.
The prefix $x_{<t}$ was produced using only seeds at $c_1,\dots,c_{t-1}$, and $J_t$ is drawn
from a kernel that does not see the keys. Formally, for each fixed context $c$, the event $\{c_t=c,\ c\notin\{c_1,\dots,c_{t-1}\}\}$ and
the restriction of $\F_{t-1}$ to it are determined by oracle entries at contexts other
than $c$ and by private randomness. If $t$ is fresh, the seeds
$\omega_{k_1}(c_t),\dots,\omega_{k_K}(c_t)$ are therefore independent of $\F_{t-1}$ and of
each other. If $J_t=j\ne i$, the token $x_t$ is a function of $\F_{t-1}$, $\omega_{k_j}(c_t)$
and private sampling randomness, hence independent of $\omega_{k_i}(c_t)$, and calibration
gives $\E[Y_t\mid\F_{t-1}]=\mu_0$. If $J_t=i$, then $x_t\sim\Gamma(p^{(i)}(\cdot\mid x_{<t}),\omega)$
with $\omega=\omega_{k_i}(c_t)$ a fresh seed, and the conditional mean is $\mu_0+\eps_s$ by the
definition of strength. Averaging over $J_t$ gives the last claim.
\end{proof}

The lemma is the precise sense in which the watermarks superpose linearly and without
cross-talk: the keys act like orthogonal spreading codes, and the detector for key $i$
sees the other $K-1$ teachers as unwatermarked text.

\section{Soft watermarks dilute quadratically}

For red--green, write $\eps(p)$ for the strength under the green-indicator score and
$\|p\|_2^2=\sum_vp(v)^2$ for the collision probability of $p$.

\begin{lemma}[Strength of red--green]\label{lem:strength}
For every law $p$,
\[
(1-e^{-\delta})\,\gamma(1-\gamma)\bigl(1-\|p\|_2^2\bigr)\;\le\;\eps(p)\;\le\;(e^{\delta}-1)\,\gamma(1-\gamma)\bigl(1-\|p\|_2^2\bigr).
\]
\end{lemma}

\begin{proof}
Let $g=p(G)$ and $Z=1+g(e^{\delta}-1)\in[1,e^{\delta}]$. Then $\Gamma(p,G)(G)=ge^{\delta}/Z$, so
$\Gamma(p,G)(G)-g=g(1-g)(e^{\delta}-1)/Z$. Since $\E g=\gamma$ and
$\mathrm{Var}(g)=\gamma(1-\gamma)\|p\|_2^2$, we have $\E[g(1-g)]=\gamma(1-\gamma)(1-\|p\|_2^2)$.
Finally $\eps(p)=\E[\Gamma(p,G)(G)]-\gamma=\E[\Gamma(p,G)(G)-g]$, and the bounds follow from
$1\le Z\le e^{\delta}$.
\end{proof}

The \emph{green-count detector} for key $i$ computes
$S=\sum_{t\in\Fr}\1[x_t\in G_i(c_t)]$ and rejects when $S\ge\gamma N+\sqrt{N\log(1/\eta)/2}$.

\begin{theorem}[Upper bound for soft watermarks]\label{thm:soft-ub}
\begin{enumerate}[label=(\alph*),leftmargin=*,itemsep=2pt]
\item The green-count detector is $\eta$-valid.
\item For every selector student, with $\eps_t=\eps(p^{(i)}(\cdot\mid x_{<t}))$ and
$\pi_t(i)=\pi_t(i\mid J_{<t},x_{<t})$, with probability at least $1-\beta$,
\[
S\;\ge\;\gamma N+\sum_{t\in\Fr}\pi_t(i)\,\eps_t-\sqrt{n\log(1/\beta)/2}.
\]
\item For the token-mixing student, if $\eps_t\ge\eps$ at all fresh positions and
$N\ge\rho n$, the detector has power $1-\beta$ as soon as
\[
n\;\ge\;\frac{\log(1/\eta)+\log(1/\beta)}{\rho^2\,\alpha_i^2\,\eps^2}.
\]
\end{enumerate}
\end{theorem}

\begin{proof}
(a) Condition on $(x,z)$, which is independent of $k_i$. The fresh positions have distinct
contexts, so the indicators $\1[x_t\in G_i(c_t)]$, $t\in\Fr$, are i.i.d.\ Bernoulli$(\gamma)$,
and Hoeffding's inequality bounds the rejection probability by $\eta$.

(b) Put $D_t=\1[t\in\Fr]\bigl(\1[x_t\in G_i(c_t)]-\gamma-\pi_t(i)\eps_t\bigr)$. Whether $t$ is
fresh is determined by $x_{<t}$, so by \cref{lem:superposition} $(D_t)$ is a martingale
difference sequence with respect to the filtration $\mathcal{G}_t$ generated by
$x_{\le t}$, $J_{\le t}$ and all seeds at the contexts $c_1,\dots,c_t$; note that
$\pi_t(i)\eps_t$ is $\mathcal{G}_{t-1}$-measurable and that
$\Pr(J_t=i\mid\mathcal{G}_{t-1})=\pi_t(i)$. Conditionally on $\mathcal{G}_{t-1}$, $D_t$ takes
values in an interval of length at most~$1$.
The Azuma--Hoeffding inequality gives $\Pr(\sum_tD_t\le-\lambda)\le e^{-2\lambda^2/n}$.

(c) Here $\pi_t(i)=\alpha_i$, so by (b) the detector rejects with probability $1-\beta$
provided $\alpha_i\eps\rho n\ge\sqrt{n\log(1/\eta)/2}+\sqrt{n\log(1/\beta)/2}$, which follows from
the stated condition because $(\sqrt a+\sqrt b)^2\le2(a+b)$.
\end{proof}

The matching lower bound holds against every detector. Its hypothesis is that the
teachers cannot be told apart by their base models: define the \emph{confusability}
$\Lambda_i\ge1$ as the least number such that
$\sum_j\alpha_j\,p^{(j)}(v\mid x_{<t})\ge p^{(i)}(v\mid x_{<t})/\Lambda_i$ for all $v$ and all
prefixes. If all teachers share one base model then $\Lambda_i=1$; in general
$\Lambda_i\le1/\alpha_i$.

\begin{theorem}[Lower bound for soft watermarks]\label{thm:soft-lb}
Let every watermarked teacher use red--green with bias at most $\delta$, and consider the
token-mixing student. Any $\eta$-valid detector for teacher $i$ with power $1-\beta$ requires
\[
n\;\ge\;\frac{(1-\beta)\log(1/\eta)-\log2}{\Lambda_i\,e^{\delta}(e^{\delta}-1)^2\,\alpha_i^2}.
\]
For $\delta\le1$ and a common base model the denominator is at most $8.1\,\delta^2\alpha_i^2$.
\end{theorem}

\begin{proof}
Let $k_i'$ be an independent copy of $k_i$ and write $k_{-i}=(k_j)_{j\ne i}$. Let $\Pr_1$ be
the law of $(k_i,k_{-i},x)$ when $x$ is the student's output, and $\Pr_0$ the law of
$(k_i,k_{-i},x')$ when $x'$ is the output of the same student with $k_i$ replaced by $k_i'$.
Under $\Pr_0$ the pair $(x',k_{-i})$ is independent of $k_i$, so validity gives
$\Pr_0(D=1)\le\eta$, while $\Pr_1(D=1)\ge1-\beta$. By the data-processing inequality and the
bound $d(a\|b)\ge a\log(1/b)-\log2$ on the binary relative entropy,
\begin{equation}\label{eq:dp}
\KL(\Pr_1\|\Pr_0)\;\ge\;(1-\beta)\log(1/\eta)-\log2 .
\end{equation}
Write $Q^{k_i,k_{-i}}$ for the law of the student's text given the keys. Convexity of
relative entropy in its second argument gives
$\KL(\Pr_1\|\Pr_0)=\E\,\KL\bigl(Q^{k_i,k_{-i}}\,\big\|\,\E_{k_i'}Q^{k_i',k_{-i}}\bigr)\le
\E\,\KL\bigl(Q^{k_i,k_{-i}}\,\big\|\,Q^{k_i',k_{-i}}\bigr)$,
and the chain rule writes the right-hand side as a sum over $t$ of expected relative
entropies between next-token laws. Fix a prefix and abbreviate $p=p^{(i)}(\cdot\mid x_{<t})$.
The two next-token laws are $q=\alpha_i\Gamma(p,G)+R$ and $q'=\alpha_i\Gamma(p,G')+R$, where
$G,G'$ are the green sets of $k_i,k_i'$ at the current context and $R$ collects the other
teachers. Every component of $q'$ is at least $e^{-\delta}$ times its base law, so
$q'\ge e^{-\delta}p/\Lambda_i$ pointwise. With $r=\Gamma(p,G)/p$ and $r'=\Gamma(p,G')/p$,
\[
\KL(q\|q')\;\le\;\chi^2(q\|q')\;=\;\alpha_i^2\sum_v\frac{p(v)^2\,(r(v)-r'(v))^2}{q'(v)}
\;\le\;\alpha_i^2\,\Lambda_i\,e^{\delta}\sum_vp(v)\,(r(v)-r'(v))^2 .
\]
As in \cref{lem:strength}, $\sum_vp(v)(r(v)-1)^2=g(1-g)(e^{\delta}-1)^2/Z^2\le(e^{\delta}-1)^2/4$,
and likewise for $r'$, so $\sum_vp(r-r')^2\le(e^{\delta}-1)^2$. Summing over $t$,
$\KL(\Pr_1\|\Pr_0)\le n\,\alpha_i^2\,\Lambda_i\,e^{\delta}(e^{\delta}-1)^2$, and \eqref{eq:dp}
finishes the proof. The numerical constant uses $e^{\delta}-1\le(e-1)\delta$ for $\delta\le1$.
\end{proof}

Together with \cref{lem:strength}, \cref{thm:soft-ub,thm:soft-lb} give the following.
Suppose that all sources, including any unwatermarked one, share a base model whose
next-token laws have collision probability bounded away from one, that all watermarked
teachers use red--green with constant $\gamma$ and bias at most $\delta\le1$, teacher $i$
having bias $\delta$, that a constant fraction of positions is fresh, that $\beta$ is a
constant, and that $\eta$ is below a constant depending on $\beta$. Then
\[
n^{\star}_i\;=\;\Theta\!\left(\frac{\log(1/\eta)}{\alpha_i^2\,\delta^2}\right).
\]
With $K$ equally weighted teachers this is $\Theta(K^2\log(1/\eta)/\delta^2)$. The role of
$\Lambda_i$ is real and not an artefact: if the teachers' base models have disjoint
supports the student's tokens reveal which teacher produced them, $\Lambda_i=1/\alpha_i$,
and the bound correctly weakens to order $1/\alpha_i$.

\section{Universal lower bounds}

The next bounds hold for every watermarking scheme, soft or sharp, and for every selector
student, mixing or segregating. The lower bound of \cref{thm:soft-lb} also extends, with a
different constant, to any scheme whose likelihood ratio lies in $[e^{-\delta},e^{\delta}]$;
the bounds below need no such assumption.

\begin{theorem}[Universal lower bounds]\label{thm:universal}
Let teacher $i$ use any scheme and consider any selector student. Suppose
$H(x_t\mid x_{<t},J_{<t},J_t=i,k_{-i})\le H$ for all $t$; in particular one may take
$H=\log|\V|$. Any $\eta$-valid detector for teacher $i$ with power $1-\beta$ satisfies
\begin{enumerate}[label=(\roman*),leftmargin=*,itemsep=2pt]
\item $\displaystyle n\,\alpha_i\,H\;\ge\;(1-\beta)\log(1/\eta)-\log2$, and
\item $\displaystyle \Pr(T_i=0)\;\le\;\beta/(1-\eta)$.
\end{enumerate}
For the token-mixing student, (ii) reads
$n\ge\log\bigl((1-\eta)/\beta\bigr)/\log\bigl(1/(1-\alpha_i)\bigr)$. For the segregating student it
reads $\beta\ge(1-\alpha_i)(1-\eta)$: no detector finds teacher $i$ in a single document with
probability much above $\alpha_i$, however long the document.
\end{theorem}

\begin{proof}
(i) Take $\Pr_1$ as in the proof of \cref{thm:soft-lb} and let $\Pr_0$ be the product of the
marginal of $k_i$ and the marginal of $(k_{-i},x)$ under $\Pr_1$. Then $(x,k_{-i})$ is
independent of $k_i$ under $\Pr_0$, \eqref{eq:dp} holds, and
$\KL(\Pr_1\|\Pr_0)=I(k_i;x\mid k_{-i})\le I(k_i;(J_t,x_t)_{t\le n}\mid k_{-i})$. Expand the
last quantity by the chain rule in the order $J_1,x_1,J_2,x_2,\dots$. Each term
$I(k_i;J_t\mid J_{<t},x_{<t},k_{-i})$ vanishes because the kernel $\pi_t$ does not see the
keys. Each term $I(k_i;x_t\mid J_{\le t},x_{<t},k_{-i})$ vanishes on $\{J_t\ne i\}$, where
$x_t$ is drawn from a law that does not involve $k_i$, and is at most $H$ on $\{J_t=i\}$.
Hence $I(k_i;x\mid k_{-i})\le H\sum_t\Pr(J_t=i)=n\alpha_iH$.

(ii) The joint density of $(J_{1:n},x,k_{-i},k_i)$ is the density of the keys times
$\prod_t\pi_t(J_t\mid J_{<t},x_{<t})\,p_{J_t}(x_t\mid x_{<t})$. On $\{T_i=0\}$ no factor
involves $k_i$, so the restriction of the law of $(x,k_{-i})$ to that event is a
sub-probability measure of mass $\Pr(T_i=0)$ that is independent of $k_i$. Validity,
applied to its normalisation, gives $\Pr(D=1,\,T_i=0)\le\eta\,\Pr(T_i=0)$. Therefore
$1-\beta\le\Pr(D=1)\le1-(1-\eta)\Pr(T_i=0)$.
\end{proof}

Part~(i) says that each token the student takes from teacher $i$ can carry at most $H$
nats about $k_i$, and that only an $\alpha_i$ fraction of the tokens are taken from
teacher~$i$. Part~(ii) says that the student must take at least one. It is a bound on
the number of tokens only when the selector spreads its choices, as token mixing does; a
student that imitates teacher $i$ on a fixed block of positions is not constrained by it.

\section{Sharp watermarks dilute linearly}

We now show that \cref{thm:universal} cannot be improved in general: under token mixing
and with enough entropy per token, the Gumbel scheme attains it up to constants.

\begin{lemma}[Gumbel scheme]\label{lem:gumbel}
Let $r_v$, $v\in\V$, be i.i.d.\ uniform on $[0,1]$ and $v^{\star}=\argmax_vr_v^{1/p(v)}$. Then
$\Pr(v^{\star}=v)=p(v)$ and $\Pr(r_{v^{\star}}\le u\mid v^{\star}=v)=u^{1/p(v)}$. In particular
$\Pr(r_{v^{\star}}\ge1-\tau\mid v^{\star}=v)\ge1-e^{-\tau/p(v)}$.
\end{lemma}

\begin{proof}
The variables $E_v=-\log(r_v)/p(v)$ are independent exponentials with rates $p(v)$, and
$v^{\star}$ is their argmin. The minimum of independent exponentials is attained at $v$ with
probability $p(v)$, and its value is $\mathrm{Exp}(1)$ and independent of the argmin. So given
$v^{\star}=v$ we have $r_{v}=e^{-p(v)E}$ with $E\sim\mathrm{Exp}(1)$, which gives the stated law;
the last bound is $(1-\tau)^{1/p}\le e^{-\tau/p}$.
\end{proof}

The \emph{tail-count detector} with threshold $\tau$ computes
$A=\#\{t\in\Fr:\ r_i(c_t)_{x_t}\ge1-\tau\}$ and rejects when $\Pr(\Bin(N,\tau)\ge A)\le\eta$. It is
$\eta$-valid for the same reason as the green-count detector. For simplicity we state its
power under the assumption that all $n$ positions are fresh.

\begin{theorem}[Upper bound for a sharp watermark]\label{thm:sharp}
Let teacher $i$ use the Gumbel scheme and suppose its next-token laws satisfy
$\max_vp^{(i)}(v\mid x_{<t})\le p_{\max}$ for all prefixes. Consider the token-mixing student
with $\alpha_i\le1/4$.
\begin{enumerate}[label=(\alph*),leftmargin=*,itemsep=2pt]
\item If $p_{\max}\le\alpha_i/2$, the tail-count detector with $\tau=\alpha_i$ has power
$1-\beta$ once
\[ n\;\ge\;\frac{36}{\alpha_i}\,\log\frac{1}{\min(\eta,\beta)} . \]
\item If $p_{\max}\le\alpha_i/(8e^2)$, the tail-count detector with $\tau=2p_{\max}$ has power
$1-\beta$ once
\[
n\;\ge\;\frac{4\log(1/\eta)}{\alpha_i\bigl(H_\infty-\log(1/\alpha_i)-4\bigr)}+\frac{10\log(1/\beta)}{\alpha_i},
\qquad H_\infty=\log(1/p_{\max}).
\]
\end{enumerate}
\end{theorem}

\begin{proof}
Let $Y_t=\1[r_i(c_t)_{x_t}\ge1-\tau]$. By \cref{lem:superposition,lem:gumbel}, conditionally
on the past $\E[Y_t]=\tau+\alpha_i(\rho_t-\tau)$ with
$\rho_t=\E_{v\sim p}[1-(1-\tau)^{1/p(v)}]\ge1-e^{-\tau/p_{\max}}$. In both cases
$\tau\ge2p_{\max}$ and $\tau\le1/4$, so $\rho_t-\tau\ge1-e^{-2}-\tfrac14\ge0.6$ and the
conditional mean is at least $\tau+0.6\,\alpha_i$. Here the past is the filtration $\mathcal{G}_{t-1}$ from the proof of \cref{thm:soft-ub}.
The lower-tail Chernoff bound applies to sums of adapted indicators whose conditional means
are bounded below, by the usual supermartingale argument.

(a) With $\tau=\alpha_i$ the null mean of $A$ is $n\alpha_i$ and the conditional means under the
student are at least $1.6\,\alpha_i$. The multiplicative Chernoff bounds give
$\Pr(\Bin(n,\alpha_i)\ge1.3\,n\alpha_i)\le e^{-0.03\,n\alpha_i}$ and
$\Pr(A\le1.3\,n\alpha_i)\le e^{-(3/16)^2(1.6\,n\alpha_i)/2}\le e^{-0.028\,n\alpha_i}$. Both are at
most $\min(\eta,\beta)$ under the stated condition, so $A\ge1.3\,n\alpha_i$ with probability
$1-\beta$ and every such $A$ is rejected.

(b) Put $a=\alpha_i/4$. By the relative-entropy form of the Chernoff bound and
$d(a\|\tau)\ge a\log(a/\tau)-a$,
$\Pr(\Bin(n,\tau)\ge na)\le\exp\bigl(-n\tfrac{\alpha_i}{4}(\log\tfrac{\alpha_i}{8p_{\max}}-1)\bigr)$,
and $\log\frac{\alpha_i}{8p_{\max}}-1\ge H_\infty-\log(1/\alpha_i)-4>0$. Under the student the
conditional means are at least $0.6\,\alpha_i$, so
$\Pr(A\le n\alpha_i/4)\le e^{-(7/12)^2(0.6\,n\alpha_i)/2}\le e^{-0.1\,n\alpha_i}$.
Since $a\ge\tau$, every $A\ge na$ has $\Pr(\Bin(n,\tau)\ge A)\le\Pr(\Bin(n,\tau)\ge na)\le\eta$
under the first condition on $n$ and is therefore rejected, and $A\ge na$ with probability
$1-\beta$ under the second.
\end{proof}

When the per-token min-entropy is a constant fraction of $\log|\V|$ and exceeds
$2\log(1/\alpha_i)+8$, part~(b) matches both parts of \cref{thm:universal} up to constant
factors. Near the edge of the hypothesis of part~(b) the first term is larger than
$\log(1/\eta)/(\alpha_iH_\infty)$ by an unbounded factor. We do not prove that a requirement
of the form $H_\infty\gtrsim\log(1/\alpha_i)$ is necessary for linear dilution; heuristically,
a token must carry about $\log K$ nats of entropy before it can single out one of $K$
teachers.

\begin{remark}[Sparse mixtures]
Under token mixing, the scores of key $i$ are a sparse mixture: a fraction $1-\alpha_i$
follow the null law and a fraction $\alpha_i$ follow the teacher's law. The standard Gumbel
detector sums $-\log(1-r)$ over tokens. A heuristic calculation, which we do not make
rigorous, and the experiments of \cref{sec:numerics} indicate that, like the green count, it
pays $1/\alpha_i^2$ at fixed entropy, although with a better constant than the tail count
when $\alpha_i$ is not small. The
tail count instead looks only at scores that are nearly impossible under the null, which is
where a sparse signal with large per-token likelihood ratio lives. The same contrast between
sum statistics and tail statistics appears in sparse normal-mixture detection, and it shows
that under dilution the detector, not only the scheme, must change. The detector needs to
know $\alpha_i$ only to within a constant; if it does not, it can scan $\tau$ over a
geometric grid of $M$ values at level $\eta/M$ each, which replaces $\log(1/\eta)$ by
$\log(M/\eta)$.
\end{remark}

\section{A perfect student segregates the watermarks}

\begin{theorem}[Segregation]\label{thm:segregation}
Consider the segregating student, whose document law is $\sum_j\alpha_jP_j$.
\begin{enumerate}[label=(\alph*),leftmargin=*,itemsep=2pt]
\item On a single document of any length, every $\eta$-valid detector for teacher $i$ has
power at most $\alpha_i+(1-\alpha_i)\eta$.
\item Let teacher $i$ use red--green with $\eps_t\ge\eps$ and $N\ge\rho n$ on its own
documents. Given $m$ documents of $n$ tokens each, generated independently given the keys, run the green-count detector
at level $\eta/m$ on each and reject if any run rejects. This test is $\eta$-valid and has
power $1-\beta$ provided
\[
m\;\ge\;\frac{\log(2/\beta)}{\alpha_i}\qquad\text{and}\qquad
n\;\ge\;\frac{\log(m/\eta)+\log(2/\beta)}{\rho^2\eps^2}.
\]
\end{enumerate}
For constant $\rho$ the total number of tokens is
$mn=O\bigl(\log(1/\beta)\log(1/(\alpha_i\eta\beta))/(\alpha_i\eps^2)\bigr)$.
\end{theorem}

\begin{proof}
(a) is \cref{thm:universal}(ii) with $\Pr(T_i=0)=1-\alpha_i$. For (b), validity is a union
bound. With probability at least $1-(1-\alpha_i)^m\ge1-\beta/2$ some document has $J_1=i$.
Conditionally on $J_1=i$ the document is teacher $i$'s own text, so the first display of
\cref{lem:superposition} holds with $\1[J_t=i]=1$ throughout, and the argument of
\cref{thm:soft-ub}(b,c) with $\alpha_i$ replaced by $1$ shows that the document is rejected
with probability at least $1-\beta/2$.
\end{proof}

Comparing with \cref{thm:soft-lb}: for a soft watermark the segregating student is
detectable with $\tilde O(1/\alpha_i)$ tokens, while the token-mixing student
\emph{requires} $\Omega(1/\alpha_i^2)$. Fidelity to the teachers therefore works against
the student. By \cref{rem:bayes} the two students give teacher $i$ the same average
weight; what differs is that the segregating student concentrates it, and concentrated
signal is cheaper to detect. A switching student with rate $\sigma$ interpolates: its runs
have length about $1/\sigma$, and the watermark of teacher $i$ is at full strength inside
its runs.

\section{Consequences}\label{sec:consequences}

\paragraph{How many teachers can be identified.}
Let $K$ teachers have equal weight, with no unwatermarked source, and suppose that each
detector is required to be $(\eta/K)$-valid, which guarantees family-wise false-positive
rate $\eta$ by a union bound.

\begin{corollary}[Multi-watermark capacity]\label{cor:capacity}
Let $K^{\star}(n)$ be the largest $K$ for which each of the $K$ teachers can be detected
from $n$ student tokens by an $(\eta/K)$-valid detector with a fixed power $1-\beta$. For
red--green teachers with a common base model, constant $\gamma$, $\delta\le1$, collision
probabilities bounded away from one and a constant fraction of fresh positions, under
token mixing,
$K^{\star}(n)=\Theta\bigl(\delta\sqrt{n/\log(K^{\star}/\eta)}\bigr)$.
For $K\ge4$ Gumbel teachers with $H_\infty\ge2\log K+8$ and all positions fresh, under
token mixing,
$K^{\star}(n)=\Omega\bigl(n/\log(K^{\star}/\eta)\bigr)$, and for every scheme and every
selector student $K^{\star}(n)=O\bigl(n\log|\V|/\log(K^{\star}/\eta)\bigr)$.
\end{corollary}

\paragraph{Unwatermarked data and laundering.}
The source $j=0$ models unwatermarked training data, and nothing in the analysis
distinguishes it from a watermarked teacher under another key. A student that takes a
fraction $\alpha_i$ of its behaviour from teacher $i$ is traced at the cost given in the
table regardless of what makes up the remaining $1-\alpha_i$. Conversely, a distiller who
wants to stay below a detection budget of $n$ tokens must keep
$\alpha_i\lesssim\sqrt{\log(1/\eta)/n}/\delta$ against a soft watermark but
$\alpha_i\lesssim\log(1/\eta)/n$ against a sharp one. Sharp schemes leave quadratically less
room for laundering by mixing.

\paragraph{A coverage barrier.}
The selector model assumes that the student reproduces teacher $i$'s law on every context.
A real student has seen the key only on the contexts in its training corpus, and in the
random-oracle model it cannot extrapolate.

\begin{proposition}[Coverage]\label{prop:coverage}
Let the student be an arbitrary randomised algorithm that sees a training corpus written
by the teachers but not the keys, and let $C_i$ be the set of contexts at which teacher
$i$ consulted its key while writing the corpus. Conditionally on the corpus, on $C_i$ and on the
student's output $x$, the seeds $\omega_{k_i}(c)$, $c\notin C_i$, are i.i.d.\ from the prior.
In particular, for a red--green key the indicators $\1[x_t\in G_i(c_t)]$ over fresh
positions with $c_t\notin C_i$ are i.i.d.\ Bernoulli$(\gamma)$, and the expected excess of the green
count over $\gamma N$ is at most the expected number of fresh positions with $c_t\in C_i$.
\end{proposition}

\begin{proof}
With lazy sampling, for every fixed set $C$ the event $\{C_i=C\}$ and the corpus on that
event are functions of teacher $i$'s seeds on $C$, of the other teachers' keys and of
sampling randomness, and the student's output is a function of the corpus and of its own
randomness. Teacher $i$'s seeds outside $C$ are never drawn on that event, so they remain
independent of all three.
\end{proof}

With contexts of $h$ tokens there are up to $|\V|^h$ contexts and a corpus of $m_i$ tokens
from teacher $i$ covers at most $m_i$ of them. The proposition shows that only student tokens on covered contexts can contribute signal,
which suggests reading $n$ in our upper bounds as the number of such tokens; this is the
theoretical counterpart of the empirical observation that watermarks keyed on long contexts are
learned poorly.

\section{Numerical illustration}\label{sec:numerics}

\begin{figure}[!b]
\centering
\includegraphics[width=0.62\textwidth]{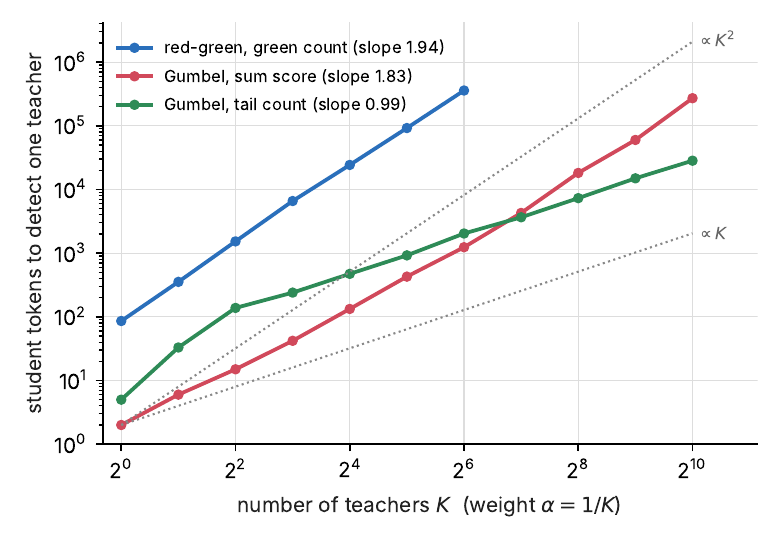}
\caption{Tokens needed to detect one of $K$ equally weighted teachers (power $0.9$,
$\eta=10^{-3}$, token-mixing student). Soft watermarks and sum statistics scale as $K^2$;
the Gumbel tail count scales as $K$.}
\label{fig:scaling}
\end{figure}

\begin{figure}[!b]
\centering
\includegraphics[width=0.62\textwidth]{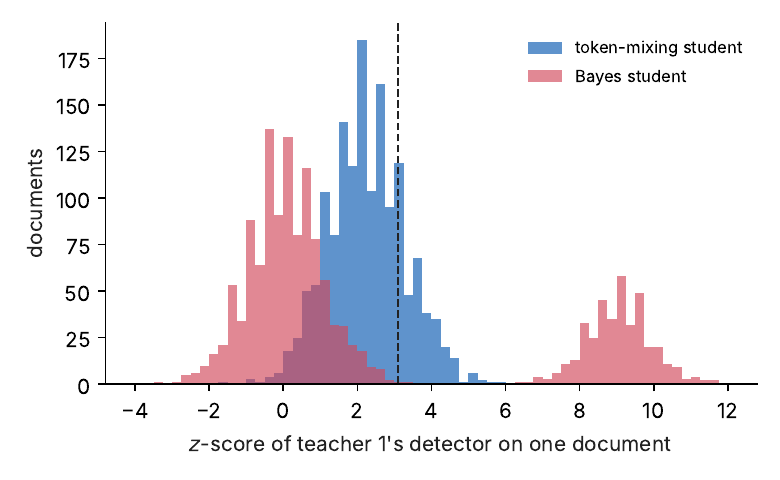}
\caption{Per-document $z$-scores of teacher~1's green-count detector, $K=4$ red--green
teachers, $n=400$ tokens. The dashed line is the rejection threshold at $\eta=10^{-3}$.}
\label{fig:segregation}
\end{figure}

The script \texttt{sim/simulate.py} checks the theory in the fresh-context model.
A token-level simulation of a four-teacher mixture reproduces the per-token laws of
\cref{lem:superposition,lem:strength,lem:gumbel}: for example, the frequency with which a
token chosen by another teacher is green for key $i$ is $0.500$\ against the predicted
$\gamma=0.5$, and the green rate of the mixture is $0.557$\ against the predicted $0.556$.
\Cref{fig:scaling} shows the number of tokens at which the detector for one of $K$ equal
teachers reaches power $0.9$ at $\eta=10^{-3}$. The fitted exponents are $1.94$\ for
the red--green count, $1.83$\ for the Gumbel sum score and $0.99$\ for the Gumbel
tail count, against the predicted $2$, $2$ and $1$. \Cref{fig:segregation} contrasts
the two students for $K=4$ and documents of $400$ tokens. The token-mixing student shifts
every document's $z$-score by the same modest amount, and $0.21$ of its documents are rejected,
a fraction that tends to one as documents grow. The Bayes student produces two clusters:
a fraction $0.26$ of documents, close to $\alpha_i=1/4$, is rejected with overwhelming
significance and the rest are indistinguishable from unwatermarked text, at any length.
For the sum score the fit is taken over $K\ge16$; at small $K$ and high entropy the sum
score has the better constant, and the tail count overtakes it near $K\approx100$.

\section{Related work}\label{sec:related}

\paragraph{Watermarks and their limits.} Red--green lists are due to
\cite{kirchenbauer2023watermark}. The Gumbel scheme was announced in
\cite{aaronson2022lecture}; the explicit rule we use appears, for example, in
\cite{kuditipudi2024robust}. Distortion-free and undetectable schemes are developed in
\cite{christ2024undetectable,kuditipudi2024robust}, and a deployed scheme is described in
\cite{dathathri2024scalable}. For a single fully watermarked source, the dependence of the
detection cost on entropy is studied in \cite{huang2023towards,lattimore2026refined};
at $\alpha_i=1$ our \cref{thm:universal}(i) is of the same form as the entropy lower bounds
there. Detection efficiency and optimal score functions under a bound on the largest token
probability are analysed in \cite{li2025statistical}. Removal by an active adversary is treated in \cite{zhang2024sand}; our students are
passive.

\paragraph{Distillation.} That students inherit a teacher's watermark is shown empirically
in \cite{sander2024radioactive,gu2024learnability}; the former also dilutes one watermarked
source with unwatermarked data. The closest work on our question is
\cite{pan2025can}. In a secondary experiment of a paper on watermark removal, they distil
from several red--green teachers with random keys at a fixed total amount of data and
observe that detection degrades as the number of sources grows, which they take to suggest
that mixing enough sources makes distillation untraceable. They describe the effect as
watermarks colliding and counteracting each other. Our \cref{lem:superposition} shows that
for independent keys the effect is dilution and not interference,
\cref{thm:soft-ub,thm:soft-lb} give its rate, and
\cref{thm:sharp,thm:segregation} show that the loss is quadratic only for
soft schemes under token mixing. Collisions between an upstream and a downstream watermark
on the same text are studied empirically in \cite{luo2025lost}; multi-user and multi-bit
schemes of a single provider in \cite{cohen2025watermarking,christ2024pseudorandom}, and the
growth of false detections with the number of user keys in \cite{fu2025multiuse}.

\paragraph{Sparse mixtures.} Detection in text of which only a fraction is watermarked,
under one key, has been analysed as a sparse-mixture problem in the tradition of
\cite{donoho2004higher}: \cite{li2025robust} obtain the detection boundary for the Gumbel
scheme under human edits and show that sum statistics are suboptimal while a truncated
goodness-of-fit test is adaptive; \cite{blanchet2026optimal} extend the boundary to a growing vocabulary with a tail of light
tokens, where it is linear in the watermarked fraction if the fraction is not too small
relative to the size of the tail and quadratic, with a shift, otherwise;
\cite{bhattacharyya2026textgrain} show that the boundary depends on the scheme; and
\cite{li2025optimal} estimate the fraction itself. Token-level attribution among several
keys within one document is considered in \cite{zhou2026token}. The linear-versus-quadratic
phenomenon for the Gumbel scheme is therefore present in that line of work, in asymptotic
exponent form and for one key. In the regime of \cite{li2025robust} the next-token laws are
nearly degenerate and the boundary is quadratic in the fraction; our \cref{thm:sharp} sits in
the opposite regime $p_{\max}\le\alpha_i/2$, and its linear scaling agrees with the linear
branch of \cite{blanchet2026optimal}, whose model nevertheless retains a dominant token. What
is new here is the multi-key distillation setting and the proof that other keys do not
interfere, non-asymptotic bounds with explicit dependence on $\eta$ and $\beta$, the matching
lower bound for soft schemes, lower bounds that hold for every scheme and every selector
student, and the segregation phenomenon.

\section{Open problems}\label{sec:open}

\begin{enumerate}[leftmargin=*,itemsep=2pt]
\item \emph{Switching students.} Determine the sample complexity as a function of the
switching rate $\sigma$ for soft watermarks. We expect a scan statistic to interpolate
between $1/\alpha_i^2$ and $1/\alpha_i$.
\item \emph{Imperfect learning.} Replace exact imitation by a student that has learned
teacher $i$'s law to within a given divergence, and combine this with the coverage barrier
to obtain bounds in terms of the number of training tokens per teacher.
\item \emph{Unknown base model and adaptive detectors.} \Cref{thm:sharp} needs a bound on
$p_{\max}$. Find a detector that adapts to unknown entropy and unknown $\alpha_i$ and is
simultaneously optimal for soft and sharp schemes.
\item \emph{Soft schemes with sparse green lists.} With $\gamma\approx\alpha_i$ and large
$\delta$ a red--green scheme becomes sharp. Characterise the trade-off between text
quality and dilution exponent along this path.
\item \emph{Beyond random oracles.} Cryptographic keys and multi-bit codes may allow a
teacher to embed an identifier that survives dilution with better constants; coordinated
key choice across providers is another direction.
\item \emph{Adversarial students.} Our students do not try to remove watermarks. Combine
dilution with paraphrasing attacks.
\end{enumerate}

\bibliographystyle{plain}
\bibliography{refs}

\begin{thebibliography}{10}

\bibitem{aaronson2022lecture}
Scott Aaronson.
\newblock My {AI} safety lecture for {UT} effective altruism.
\newblock Shtetl-Optimized (blog), \url{https://scottaaronson.blog/?p=6823},
  2022.

\bibitem{bhattacharyya2026textgrain}
Swapnaneel Bhattacharyya and Soham Bonnerjee.
\newblock {textGrain} watermarking is harder to detect: can sum-tests still do
  it optimally?, 2026.
\newblock arXiv:2610.17655.

\bibitem{blanchet2026optimal}
Jose~H. Blanchet, T.~Tony Cai, Xiang Li, Hao Liu, Qi~Long, and Weijie~J. Su.
\newblock Optimal watermark localization in mixed-source large language model
  texts, 2026.
\newblock arXiv:2608.14906.

\bibitem{christ2024pseudorandom}
Miranda Christ and Sam Gunn.
\newblock Pseudorandom error-correcting codes.
\newblock In {\em Advances in Cryptology -- CRYPTO 2024}, pages 325--347, 2024.

\bibitem{christ2024undetectable}
Miranda Christ, Sam Gunn, and Or~Zamir.
\newblock Undetectable watermarks for language models.
\newblock In {\em Proceedings of the 37th Conference on Learning Theory},
  volume 247 of {\em PMLR}, pages 1125--1139, 2024.
\newblock arXiv:2306.09194.

\bibitem{cohen2025watermarking}
Aloni Cohen, Alexander Hoover, and Gabe Schoenbach.
\newblock Watermarking language models for many adaptive users.
\newblock In {\em IEEE Symposium on Security and Privacy}, pages 2583--2601,
  2025.
\newblock arXiv:2405.11109.

\bibitem{dathathri2024scalable}
Sumanth Dathathri, Abigail See, Sumedh Ghaisas, Po-Sen Huang, Rob McAdam,
  Johannes Welbl, et~al.
\newblock Scalable watermarking for identifying large language model outputs.
\newblock {\em Nature}, 634:818--823, 2024.

\bibitem{donoho2004higher}
David Donoho and Jiashun Jin.
\newblock Higher criticism for detecting sparse heterogeneous mixtures.
\newblock {\em The Annals of Statistics}, 32(3):962--994, 2004.

\bibitem{fu2025multiuse}
Zihao Fu and Chris Russell.
\newblock Multi-use {LLM} watermarking and the false detection problem, 2025.
\newblock arXiv:2506.15975.

\bibitem{gu2024learnability}
Chenchen Gu, Xiang~Lisa Li, Percy Liang, and Tatsunori Hashimoto.
\newblock On the learnability of watermarks for language models.
\newblock In {\em International Conference on Learning Representations}, 2024.
\newblock arXiv:2312.04469.

\bibitem{huang2023towards}
Baihe Huang, Hanlin Zhu, Banghua Zhu, Kannan Ramchandran, Michael~I. Jordan,
  Jason~D. Lee, and Jiantao Jiao.
\newblock Towards optimal statistical watermarking, 2023.
\newblock arXiv:2312.07930.

\bibitem{kirchenbauer2023watermark}
John Kirchenbauer, Jonas Geiping, Yuxin Wen, Jonathan Katz, Ian Miers, and Tom
  Goldstein.
\newblock A watermark for large language models.
\newblock In {\em Proceedings of the 40th International Conference on Machine
  Learning}, volume 202 of {\em PMLR}, pages 17061--17084, 2023.
\newblock arXiv:2301.10226.

\bibitem{kuditipudi2024robust}
Rohith Kuditipudi, John Thickstun, Tatsunori Hashimoto, and Percy Liang.
\newblock Robust distortion-free watermarks for language models.
\newblock {\em Transactions on Machine Learning Research}, 2024.
\newblock arXiv:2307.15593.

\bibitem{lattimore2026refined}
Tor Lattimore.
\newblock Refined detection for {G}umbel watermarking, 2026.
\newblock arXiv:2603.30017.

\bibitem{li2025statistical}
Xiang Li, Feng Ruan, Huiyuan Wang, Qi~Long, and Weijie~J. Su.
\newblock A statistical framework of watermarks for large language models:
  Pivot, detection efficiency and optimal rules.
\newblock {\em The Annals of Statistics}, 53(1):322--351, 2025.

\bibitem{li2025robust}
Xiang Li, Feng Ruan, Huiyuan Wang, Qi~Long, and Weijie~J. Su.
\newblock Robust detection of watermarks for large language models under human
  edits.
\newblock {\em Journal of the Royal Statistical Society Series B},
  88(2):491--515, 2026.
\newblock arXiv:2411.13868.

\bibitem{li2025optimal}
Xiang Li, Garrett Wen, Weiqing He, Jiayuan Wu, Qi~Long, and Weijie~J. Su.
\newblock Optimal estimation of watermark proportions in hybrid {AI}-human
  texts, 2025.
\newblock arXiv:2506.22343.

\bibitem{luo2025lost}
Yiyang Luo, Ke~Lin, Chao Gu, Jiahui Hou, Lijie Wen, and Ping Luo.
\newblock Lost in overlap: Exploring logit-based watermark collision in {LLM}s.
\newblock In {\em Findings of the Association for Computational Linguistics:
  NAACL 2025}, pages 620--637, 2025.
\newblock arXiv:2403.10020.

\bibitem{pan2025can}
Leyi Pan, Aiwei Liu, Shiyu Huang, Yijian Lu, Xuming Hu, Lijie Wen, Irwin King,
  and Philip~S. Yu.
\newblock Can {LLM} watermarks robustly prevent unauthorized knowledge
  distillation?
\newblock In {\em Proceedings of the 63rd Annual Meeting of the Association for
  Computational Linguistics}, pages 13228--13251, 2025.
\newblock arXiv:2502.11598.

\bibitem{sander2024radioactive}
Tom Sander, Pierre Fernandez, Alain Durmus, Matthijs Douze, and Teddy Furon.
\newblock Watermarking makes language models radioactive.
\newblock In {\em Advances in Neural Information Processing Systems 37}, 2024.
\newblock arXiv:2402.14904.

\bibitem{zhang2024sand}
Hanlin Zhang, Benjamin~L. Edelman, Danilo Francati, Daniele Venturi, Giuseppe
  Ateniese, and Boaz Barak.
\newblock Watermarks in the sand: Impossibility of strong watermarking for
  language models.
\newblock In {\em Proceedings of the 41st International Conference on Machine
  Learning}, volume 235 of {\em PMLR}, pages 58851--58880, 2024.
\newblock arXiv:2311.04378.

\bibitem{zhou2026token}
Rui Zhou, Licheng Zhao, Chao Shen, and Wenqiang Pu.
\newblock Token-level attribution of multi-mode {LLM} watermarks: Optimal rule
  and belief weighting, 2026.
\newblock arXiv:2610.23601.

\end{thebibliography}

\end{document}